%% file: stillsuit_arxiv.tex
\documentclass{article}

\usepackage{microtype}
\usepackage{graphicx}
\usepackage{booktabs}
\usepackage{hyperref}
\usepackage{amsmath,amssymb,mathtools,amsthm}
\usepackage{algorithm}
\usepackage{algorithmic}
\usepackage[preprint]{icml2027}

\newtheorem{theorem}{Theorem}
\newtheorem{corollary}{Corollary}

\icmltitlerunning{Stillsuit: Envelope-Aware Dynamics-Consistent Test-Time Filtering for Continuous Control}

\input{generated_macros}

\begin{document}

\twocolumn[
\icmltitle{Stillsuit: Envelope-Aware Dynamics-Consistent Test-Time Filtering\texorpdfstring{\\}{ }for Continuous Control Under Sensor Corruption and Dynamics Shift}

\begin{icmlauthorlist}
\icmlauthor{Jaymari Chua}{deloitte}
\end{icmlauthorlist}

\icmlaffiliation{deloitte}{Deloitte, Australia}
\icmlcorrespondingauthor{Jaymari Chua}{jaymchua@deloitte.com.au}

\icmlkeywords{Reinforcement Learning, Continuous Control, Test-Time Robustness, Robust Filtering, State Estimation, MuJoCo}

\vskip 0.3in
]

\printAffiliationsAndNotice{}

\input{stillsuit_body}

\end{document}

%% file: generated_macros.tex
\newcommand{\NModels}{60}

\newcommand{\TotalEvalEps}{12,000}
\newcommand{\ConvergedCoverageNote}{all 60 converged policies spanning 3 MuJoCo v5 environments, 4 RL algorithms (PPO, DR-PPO, SAC, DR-SAC), and 5 training seeds}
\newcommand{\BaseNom}{100.0\%}
\newcommand{\SSNom}{-0.4\%}
\newcommand{\SSNomCI}{0.7\%}

\newcommand{\SSNomPBaseEq}{$p = 0.446$}

\newcommand{\ClampNom}{-0.1\%}
\newcommand{\HampelNom}{-24.8\%}
\newcommand{\KalmanNom}{-2.0\%}
\newcommand{\EMANom}{-3.5\%}
\newcommand{\MedNom}{-46.9\%}

\newcommand{\SSMassLow}{-3.7\%}

\newcommand{\ClampMassLow}{-2.2\%}

\newcommand{\SSGaussHi}{-2.3\%}

\newcommand{\KalmanGaussHi}{+1.6\%}

\newcommand{\BaseImpLow}{27.6\%}
\newcommand{\SSImpLow}{+36.4\%}
\newcommand{\SSImpLowCI}{7.0\%}
\newcommand{\SSImpLowWins}{55/60}

\newcommand{\BaseImpHi}{17.3\%}
\newcommand{\SSImpHi}{+33.8\%}
\newcommand{\SSImpHiCI}{7.0\%}
\newcommand{\SSImpHiWins}{55/60}

\newcommand{\BaseComb}{24.4\%}
\newcommand{\SSComb}{+13.5\%}
\newcommand{\SSCombCI}{4.7\%}
\newcommand{\SSCombWins}{48/60}

\newcommand{\SSCombPBaseEq}{$p < 10^{-4}$}
\newcommand{\SSCombPClampEq}{$p = 0.0004$}
\newcommand{\ClampComb}{+6.0\%}
\newcommand{\HampelComb}{+7.0\%}
\newcommand{\KalmanComb}{+4.1\%}

\newcommand{\SSvsClampComb}{+7.5~pp}

\newcommand{\SSPhys}{-1.0\%}

\newcommand{\SSPhysPBaseEq}{$p = 0.039$}

\newcommand{\HampelPhys}{-17.8\%}

\newcommand{\MedPhys}{-36.0\%}

\newcommand{\SSGauss}{-1.2\%}

\newcommand{\BaseImp}{22.4\%}
\newcommand{\SSImp}{+35.1\%}

\newcommand{\SSImpWins}{56/60}

\newcommand{\SSImpPBaseEq}{$p < 10^{-4}$}
\newcommand{\SSImpPClampEq}{$p < 10^{-4}$}
\newcommand{\ClampImp}{+11.5\%}
\newcommand{\HampelImp}{+20.6\%}
\newcommand{\KalmanImp}{+5.9\%}
\newcommand{\EMAImp}{+1.4\%}

\newcommand{\SSvsClampImp}{+23.6~pp}
\newcommand{\SSvsClampImpWins}{54/60}

\newcommand{\SSNoisy}{+16.3\%}

\newcommand{\SSNoisyPClampEq}{$p < 10^{-4}$}
\newcommand{\ClampNoisy}{+5.8\%}

\newcommand{\SSvsClampNoisy}{+10.5~pp}

\newcommand{\SSPert}{+8.6\%}
\newcommand{\SSPertCI}{2.3\%}
\newcommand{\SSPertWins}{53/60}

\newcommand{\SSPertPBaseEq}{$p < 10^{-4}$}

\newcommand{\ClampPert}{+3.1\%}
\newcommand{\HampelPert}{-6.5\%}
\newcommand{\KalmanPert}{+1.6\%}
\newcommand{\EMAPert}{-0.6\%}
\newcommand{\MedPert}{-21.1\%}

\newcommand{\AblNoDynImp}{+8.5\%}
\newcommand{\AblNoInnovImp}{+17.1\%}
\newcommand{\AblNoEnvImp}{+33.8\%}
\newcommand{\AblGainDynImp}{+26.6~pp}
\newcommand{\AblGainInnovImp}{+18.0~pp}
\newcommand{\AblNoDynComb}{+1.1\%}
\newcommand{\AblNoInnovComb}{+5.2\%}

\newcommand{\AblGainDynComb}{+12.4~pp}
\newcommand{\AblGainInnovComb}{+8.4~pp}

\newcommand{\AblNoEnvPert}{+8.4\%}

\newcommand{\TrigNom}{0.77\%}
\newcommand{\TrigImpFive}{51.6\%}
\newcommand{\TrigImpTen}{75.2\%}
\newcommand{\TrigComb}{51.6\%}

%% file: stillsuit_body.tex
\begin{abstract}
Deployed reinforcement learning (RL) policies for continuous control often run as frozen black-box binaries with no access to privileged state, simulator resets, or gradient updates. Under deployment, sensor faults such as impulsive spikes and zero-dropouts, especially when compounded by unmodeled mass or friction shifts, rapidly destabilize nominal locomotion policies. Classical test-time filters face a sharp trade-off: unconditional smoothing (exponential moving averages, rolling medians) introduces phase lag that collapses bipedal balance on clean rollouts, window-based outlier filters (Hampel) misclassify fast contact impulses as faults, linear Kalman filters absorb unbounded spikes linearly, and quantile state clamping projects spikes to the boundary rather than the true interior state while missing interior dropouts completely. We present \textbf{Stillsuit v2.1}, a training-free, calibration-only test-time observation wrapper requiring only 20 clean nominal rollouts and $\mathcal{O}(d^2)$ operations per step. Stillsuit combines a bounded one-step ridge affine dynamics predictor, a calibrated reachable-envelope gate, a quantile-safe innovation gate with noise-floor protection, and hard interior dynamics substitution with exact identity pass-through on nominal inliers. We prove (Theorem~\ref{thm:iss}) that Stillsuit guarantees unconditional global state boundedness under arbitrary unbounded corruption, exact zero-distortion pass-through on nominal inliers, and strictly tighter worst-case estimation error than state clamping on interior states. Evaluated across \ConvergedCoverageNote{} against five non-trivial baselines across ten perturbation conditions (\TotalEvalEps{} held-out episodes), Stillsuit delivers \SSImp{} paired return gain on impulsive corruption (\SSvsClampImp{} over StateClamp, \SSImpPBaseEq{}, \SSImpWins{} wins), \SSComb{} under combined physics shift and sensor noise (\SSvsClampComb{} over StateClamp, \SSCombPClampEq{}), and \SSPert{} across all nine perturbed conditions (\SSPertPBaseEq{}), while explicitly maintaining near-inert nominal (\SSNom{}), physics-shift (\SSPhys{}), and dense Gaussian (\SSGauss{}) margins.
\end{abstract}

\section{Introduction}
\label{sec:intro}

Continuous-control policies trained with deep reinforcement learning algorithms such as PPO \citep{schulman2017ppo} and SAC \citep{haarnoja2018sac} achieve high locomotion return on nominal benchmarks \citep{todorov2012mujoco,towers2024gymnasium}, yet remain brittle when deployed under simultaneous sensor faults and physical parameter drift. Even policies hardened during training with domain randomization \citep{tobin2017domainrand,peng2018domainrand} suffer severe degradation when deployment observations experience intermittent high-magnitude spikes or zero-dropouts: across our benchmark, mean return drops from \BaseNom{} nominal to \BaseImp{} under sparse impulsive corruption and \BaseComb{} under combined mass/friction shift and sensor noise.

Retraining for every new failure mode is often infeasible: policies ship as frozen inference graphs, and deployment loops cannot use privileged simulator state or online gradients \citep{sun2020ttt,hansen2021pad}. A practical test-time defense must act only at the observation interface, treat $\pi$ as a black box, calibrate from clean nominal telemetry, and run in sub-millisecond latency.

\begin{figure*}[t]
\centering
\includegraphics[width=\textwidth]{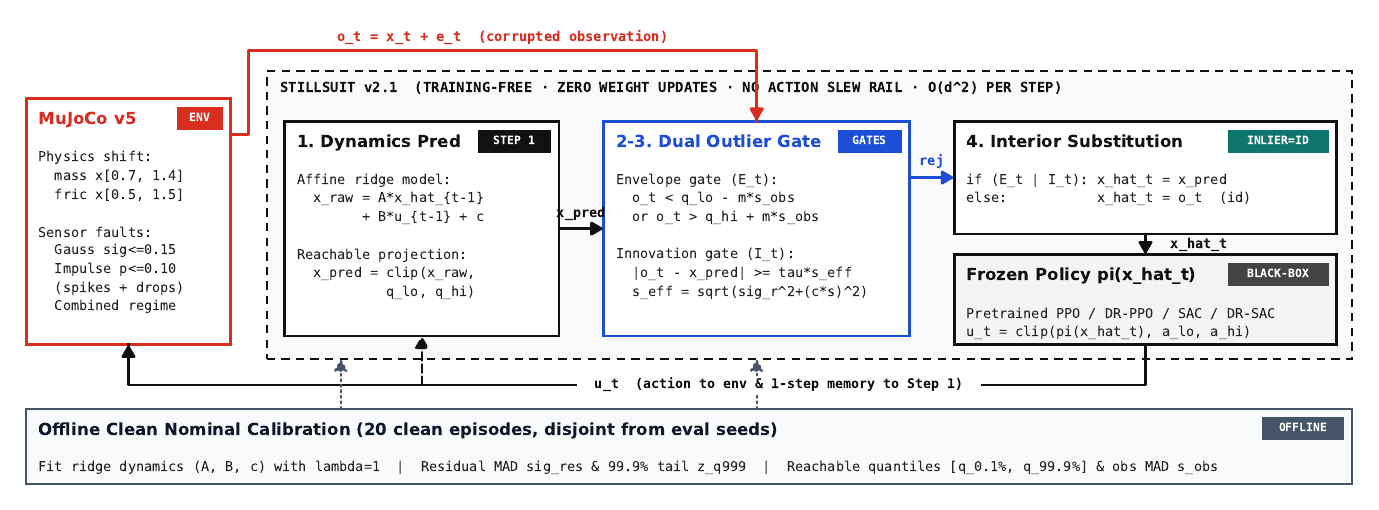}
\caption{Stillsuit v2.1 test-time observation wrapper. Offline calibration (bottom) fits a regularized one-step affine dynamics model $(A, B, c)$, residual scale $\sigma_{\mathrm{res}}$, $99.9\%$ residual tail $z_{q999}$, and reachable quantiles $[q_{\mathrm{lo}}, q_{\mathrm{hi}}]$ from 20 clean nominal rollouts. Online (top), each observation $o_t$ is checked against a reachable-envelope gate $\mathcal{E}_t$ and a quantile-safe dynamics-innovation gate $\mathcal{I}_t$. Flagged coordinates receive the bounded interior dynamics prediction $\hat{x}_t$; all nominal inliers pass through as the exact identity $o_t$ with zero phase lag. No action slew-rate rail is applied.}
\label{fig:arch}
\end{figure*}

Designing such an interface is harder than applying off-the-shelf signal processing. Every classical test-time filter fails on a distinct regime of continuous control:
\begin{enumerate}
    \item \textbf{Unconditional smoothing destroys bipedal balance.} A 3-step rolling median (\texttt{RollingMedian}) adds one-step phase lag that collapses clean nominal return by \MedNom{} and physics-shift return by \MedPhys{}. Even a light EMA (\texttt{LightEMA}, $\alpha{=}0.85$) drops nominal return by \EMANom{} while recovering only \EMAImp{} under impulses.
    \item \textbf{Window-based outlier filters misclassify contact dynamics.} A 5-step Hampel filter (\texttt{Hampel}, \citealt{hampel1974influence}) flags legitimate footstrike transitions as outliers, degrading nominal return by \HampelNom{} and physics-shift return by \HampelPhys{}.
    \item \textbf{Linear state estimation absorbs spikes linearly.} A linear Kalman filter (\texttt{KalmanAR}, \citealt{kalman1960new}) with the same calibrated affine dynamics preserves nominal performance (\KalmanNom{}), but its gain $K(o_t - \hat{x}_t)$ propagates unbounded spikes into the estimate, yielding only \KalmanImp{} on impulsive noise.
    \item \textbf{Quantile clamping projects to the boundary and misses dropouts.} \texttt{StateClamp} preserves nominal return (\ClampNom{}) and is a strong baseline (\ClampImp{} on impulses), but maps every exterior spike to $q_{\mathrm{lo}}$ or $q_{\mathrm{hi}}$ rather than the true interior state and fails on interior faults such as zero-dropouts.
\end{enumerate}

We introduce \textbf{Stillsuit v2.1}, a four-step, calibration-only \emph{Envelope-Aware Dynamics-Consistent Robust Filter} (Figure~\ref{fig:arch}). First, it fits a regularized one-step affine dynamics model $(A, B, c)$ on clean nominal rollouts and projects each prediction $\hat{x}_t$ into the calibrated reachable box $[q_{\mathrm{lo}}, q_{\mathrm{hi}}]$. Second, it evaluates two coordinate-wise gates: a reachable-envelope gate $\mathcal{E}_t$ that guarantees global boundedness against arbitrary spikes, and a quantile-safe dynamics-innovation gate $\mathcal{I}_t$ scaled by a noise-floor-protected residual scale $s_{\mathrm{eff}}$. Third, it substitutes the bounded prediction on flagged coordinates ($\tilde{x}_{t,i} = \hat{x}_{t,i}$) and passes all nominal inliers through unchanged ($\tilde{x}_{t,i} = o_{t,i}$). Unlike prior wrappers that also clamp action slew rates, Stillsuit v2.1 acts strictly on observations, since slew clamping hurt recovery during rapid post-contact stabilization.

Our contributions are fourfold:
\begin{itemize}
    \item \textbf{Method (Section~\ref{sec:method}):} A four-line, training-free test-time observation filter that eliminates phase lag on nominal inliers while recovering interior states from both exterior spikes and interior zero-dropouts at $\mathcal{O}(d^2)$ cost per step.
    \item \textbf{Theory (Section~\ref{sec:theory}):} Theorem~\ref{thm:iss} and Corollary~\ref{cor:burst} establishing (i) unconditional global boundedness and $L_\pi$-Lipschitz policy perturbation bounds under unbounded corruption, (ii) exact zero-distortion pass-through on nominal inliers, (iii) strict worst-case estimation dominance over \texttt{StateClamp} on interior states, and (iv) instantaneous zero-lag recovery after multi-step corrupted bursts.
    \item \textbf{Apples-to-Apples Empirical Benchmark (Section~\ref{sec:results}):} A rigorous evaluation across \NModels{} converged MuJoCo v5 policies (\TotalEvalEps{} held-out episodes) comparing Stillsuit against five real signal-processing baselines under paired noise streams, Holm-Bonferroni corrected Wilcoxon tests, and 10,000-resample bootstrap confidence intervals.
    \item \textbf{Disciplined Scope and Ablations (Section~\ref{sec:ablation}):} Full component ablations isolating the contribution of dynamics prediction (\AblGainDynImp{} on impulsive, $p < 10^{-4}$) and innovation gating (\AblGainInnovImp{}, $p < 10^{-4}$), alongside transparent disclosure of minor margins on nominal (\SSNom{}), light-mass shift (\SSMassLow{}), and dense Gaussian noise (\SSGaussHi{}).
\end{itemize}

\section{Problem Formulation and Threat Model}
\label{sec:problem}

Consider a discrete-time continuous-control environment with state $x_t \in \mathbb{R}^d$, action space $\mathcal{A} = [a_{\mathrm{lo}}, a_{\mathrm{hi}}] \subset \mathbb{R}^m$, and transition dynamics $x_{t+1} = f_{\theta}(x_t, u_t)$, where $\theta$ denotes physical parameters (link masses and contact friction). At nominal training time, $\theta = \theta_0$ (or $\theta \sim p_{\mathrm{DR}}(\theta)$ under domain randomization) and the agent observes clean state measurements $o_t = x_t$.

At deployment, the environment may exhibit both physical parameter mismatch $\theta \neq \theta_0$ and additive or replacement sensor corruption $o_t = x_t + e_t$, where $e_t \in \mathbb{R}^d$ combines dense measurement noise and sparse high-magnitude faults (spikes or zero-dropouts). A test-time interface wrapper $\Phi$ maintains an internal state $h_t$ and maps the observation stream to a sanitized policy input $\tilde{x}_t = \Phi(o_t, h_{t-1}, u_{t-1})$, after which the frozen policy outputs $u_t = \mathrm{clip}(\pi(\tilde{x}_t), a_{\mathrm{lo}}, a_{\mathrm{hi}})$.

We enforce four strict deployment constraints:
\begin{enumerate}
    \item \textbf{Frozen black-box policy:} No gradient updates, weight modifications, or internal layer access to $\pi$.
    \item \textbf{No privileged state:} $\Phi$ observes only $(o_t, u_{t-1})$ and has no knowledge of true state $x_t$, physical parameters $\theta$, or fault timings.
    \item \textbf{Clean nominal calibration only:} $\Phi$ may record $K{=}20$ clean rollouts of $\pi$ on $\theta_0$ with seeds disjoint from evaluation. No fault samples are used.
    \item \textbf{Real-time compute budget:} Per-step inference overhead must remain $\mathcal{O}(d^2)$ (under $50\,\mu\mathrm{s}$ in CPU NumPy) with zero inner optimization loops.
\end{enumerate}

\paragraph{Perturbation Taxonomy.}
To test both target regimes and potential failure modes, we evaluate ten conditions: clean \texttt{nominal}; four pure physics shifts (\texttt{mass\_0.7}, \texttt{mass\_1.4}, \texttt{friction\_0.5}, \texttt{friction\_1.5}); two dense Gaussian noise levels ($\sigma \in \{0.05, 0.15\} \odot s_{\mathrm{obs}}$); two sparse impulsive corruption levels ($p \in \{0.05, 0.10\}$ per coordinate per step, consisting of 80\% symmetric spikes $\pm 5 s_{\mathrm{obs}}$ and 20\% zero-dropouts $o_{t,i} \leftarrow 0$); and a \texttt{combined\_shift\_noise} stress regime pairing $1.3\times$ mass, $0.6\times$ friction, Gaussian $\sigma{=}0.08$, and $p{=}0.05$ impulses of magnitude $4 s_{\mathrm{obs}}$. The 20\% zero-dropouts model dropped encoder or IMU packets and lie inside $[q_{\mathrm{lo}}, q_{\mathrm{hi}}]$ whenever $0 \in [q_{\mathrm{lo},i}, q_{\mathrm{hi},i}]$, defeating pure range clamping.

\section{Method: Stillsuit v2.1}
\label{sec:method}

Stillsuit v2.1 separates offline nominal calibration (Section~\ref{sec:cal}) from a four-step online filtering loop (Section~\ref{sec:online}), followed by formal stability and dominance guarantees (Section~\ref{sec:theory}).

\subsection{Offline Clean Nominal Calibration}
\label{sec:cal}

Given $K{=}20$ clean nominal rollouts collecting $N_{\mathrm{cal}}$ transitions $\{(x_k, u_k, x'_k)\}_{k=1}^{N_{\mathrm{cal}}}$ with one-step increments $\Delta x_k = x'_k - x_k$, we compute per-coordinate robust statistics:
\begin{align}
    s_{\mathrm{obs}, i} &= 1.4826 \cdot \mathrm{median}_k |x_{k,i} - \mathrm{median}_j(x_{j,i})|, \\
    q_{\mathrm{lo}, i} &= Q_{0.001}(x_{\cdot, i}), \qquad q_{\mathrm{hi}, i} = Q_{0.999}(x_{\cdot, i}),
\end{align}
falling back to the empirical standard deviation (floored at $10^{-3}$) if any coordinate has degenerate MAD below $10^{-4}$.

Next, we fit a standardized ridge regression model predicting the state increment $\Delta x_k$ from $(x_k, u_k)$. Let $\tilde{z}_k = [(x_k - \mu_x) \oslash \sigma_x,\; (u_k - \mu_u) \oslash \sigma_u,\; 1]^\top \in \mathbb{R}^{d+m+1}$ and $y_k = \Delta x_k \oslash \sigma_x$. Solving
\begin{equation}
    W^\star = \arg\min_{W} \sum_{k=1}^{N_{\mathrm{cal}}} \| y_k - W^\top \tilde{z}_k \|_2^2 + \lambda \| W_{1:d+m, :} \|_F^2
\end{equation}
with ridge penalty $\lambda{=}1$ (leaving the bias row unpenalized) and unstandardizing yields an affine one-step predictor
\begin{equation}
    x'_{k} \approx A x_k + B u_k + c.
\end{equation}
Evaluating one-step residuals $r_k = x'_k - (A x_k + B u_k + c)$ on the calibration set gives the per-coordinate residual MAD scale $\sigma_{\mathrm{res},i}$ and the empirical $99.9\%$ standardized residual quantile
\begin{equation}
    z_{q999, i} = Q_{0.999}\!\left( |r_{\cdot, i}| / \sigma_{\mathrm{res}, i} \right).
\end{equation}
Calibration requires a single linear solve of size $(d+m+1) \times (d+m+1)$ (at most $24 \times 24$ in MuJoCo v5) and finishes in under $0.2$ seconds per policy.

\subsection{Online Four-Step Robust Filter}
\label{sec:online}

Before deployment, Stillsuit precomputes three fixed per-coordinate vectors from the calibration artifact:
\begin{align}
    e_{\mathrm{lo}, i} &= q_{\mathrm{lo}, i} - m_{\mathrm{env}} s_{\mathrm{obs}, i}, \nonumber\\
    e_{\mathrm{hi}, i} &= q_{\mathrm{hi}, i} + m_{\mathrm{env}} s_{\mathrm{obs}, i}, \label{eq:env_bounds}\\
    s_{\mathrm{eff}, i} &= \sqrt{\sigma_{\mathrm{res}, i}^2 + (c_{\mathrm{floor}} s_{\mathrm{obs}, i})^2}, \label{eq:seff}\\
    \tau_i &= \max\!\left( q_{\mathrm{mult}}\, z_{q999, i} \frac{\sigma_{\mathrm{res}, i}}{s_{\mathrm{eff}, i}},\; \tau_{\mathrm{rej}} \right), \label{eq:tau}
\end{align}
using universal, environment-agnostic defaults $m_{\mathrm{env}}{=}2.0$, $c_{\mathrm{floor}}{=}0.50$, $q_{\mathrm{mult}}{=}1.35$, and $\tau_{\mathrm{rej}}{=}6.0$. Algorithm~\ref{alg:stillsuit} summarizes the online loop.

\begin{algorithm}[t]
\caption{Stillsuit v2.1 Online Filter (Per Timestep $t$)}
\label{alg:stillsuit}
\begin{algorithmic}[1]
\REQUIRE Observation $o_t \in \mathbb{R}^d$; calibration $(A, B, c, q_{\mathrm{lo}}, q_{\mathrm{hi}}, e_{\mathrm{lo}}, e_{\mathrm{hi}}, s_{\mathrm{eff}}, \tau)$; previous $(\tilde{x}_{t-1}, u_{t-1})$.
\IF{$t = 0$}
    \STATE $\mathcal{E}_0 \leftarrow (o_0 < e_{\mathrm{lo}}) \lor (o_0 > e_{\mathrm{hi}})$
    \STATE $\tilde{x}_0 \leftarrow \mathbf{1}_{\mathcal{E}_0} \odot \mathrm{clip}(o_0, q_{\mathrm{lo}}, q_{\mathrm{hi}}) + (1 - \mathbf{1}_{\mathcal{E}_0}) \odot o_0$
\ELSE
    \STATE $\hat{x}_t \leftarrow \mathrm{clip}(A \tilde{x}_{t-1} + B u_{t-1} + c,\; q_{\mathrm{lo}},\; q_{\mathrm{hi}})$ \hfill \textit{// Step 1}
    \STATE $\mathcal{E}_t \leftarrow (o_t < e_{\mathrm{lo}}) \lor (o_t > e_{\mathrm{hi}})$ \hfill \textit{// Step 2}
    \STATE $\mathcal{I}_t \leftarrow |o_t - \hat{x}_t| \ge \tau \odot s_{\mathrm{eff}}$ \hfill \textit{// Step 3}
    \STATE $\tilde{x}_t \leftarrow \mathbf{1}_{\mathcal{E}_t \lor \mathcal{I}_t} \odot \hat{x}_t + (1 - \mathbf{1}_{\mathcal{E}_t \lor \mathcal{I}_t}) \odot o_t$ \hfill \textit{// Step 4}
\ENDIF
\STATE $u_t \leftarrow \mathrm{clip}(\pi(\tilde{x}_t), a_{\mathrm{lo}}, a_{\mathrm{hi}})$
\RETURN $u_t$
\end{algorithmic}
\end{algorithm}

\paragraph{Design Rationale.}
Each element of Algorithm~\ref{alg:stillsuit} directly addresses a concrete failure mode observed in continuous control:
\begin{itemize}
    \item \textbf{Reachable projection of $\hat{x}_t$ (Step 1):} Even if an affine model extrapolates aggressively during a multi-step fault or under shifted mass, clipping $\hat{x}_t$ to $[q_{\mathrm{lo}}, q_{\mathrm{hi}}]$ guarantees that substituted states never drift outside the policy's training support.
    \item \textbf{Wide envelope margin $m_{\mathrm{env}}{=}2.0$ (Step 2):} Tight boundary clamping ($m_{\mathrm{env}}{=}0$) triggers on legitimate slightly faster velocities under light-mass shifts (\texttt{mass\_0.7}). Widening the envelope gate to $q \pm 2 s_{\mathrm{obs}}$ leaves legitimate physical excursions untouched while still catching unbounded exterior spikes with certainty.
    \item \textbf{Noise-floor protection $c_{\mathrm{floor}}{=}0.50$ (Eq.~\ref{eq:seff}):} On smooth coordinates (e.g., torso height), the nominal one-step residual $\sigma_{\mathrm{res},i}$ can be $50\times$ smaller than $s_{\mathrm{obs},i}$. Under dense Gaussian noise ($\sigma{=}0.15 s_{\mathrm{obs}}$), dividing by raw $\sigma_{\mathrm{res},i}$ would trigger the innovation gate on every step, causing open-loop drift. Adding $(0.5 s_{\mathrm{obs},i})^2$ in quadrature ensures that $\tau_i s_{\mathrm{eff},i} \ge 3.0 s_{\mathrm{obs},i}$, keeping the gate quiet under dense Gaussian noise while cleanly catching $4\text{--}5 s_{\mathrm{obs}}$ impulses and large zero-dropouts.
    \item \textbf{Quantile-safe threshold $z_{q999}$ (Eq.~\ref{eq:tau}):} MuJoCo contact dynamics produce heavy-tailed one-step velocity jumps at footstrike. Scaling the threshold by $1.35\, z_{q999,i} (\sigma_{\mathrm{res},i}/s_{\mathrm{eff},i})$ ensures the effective cutoff $\tau_i s_{\mathrm{eff},i} \ge 1.35\, z_{q999,i} \sigma_{\mathrm{res},i}$, eliminating false triggers on clean nominal contact impulses.
    \item \textbf{Hard interior substitution over linear blending (Step 4):} Unlike a linear Kalman update $\hat{x}_t + K(o_t - \hat{x}_t)$, which has an unbounded influence function \citep{huber1964robust}, redescending hard substitution completely zeroes the influence of flagged spikes while passing inliers through as the exact identity with zero phase lag.
\end{itemize}

\begin{figure*}[t]
\centering
\includegraphics[height=0.40\textheight,keepaspectratio]{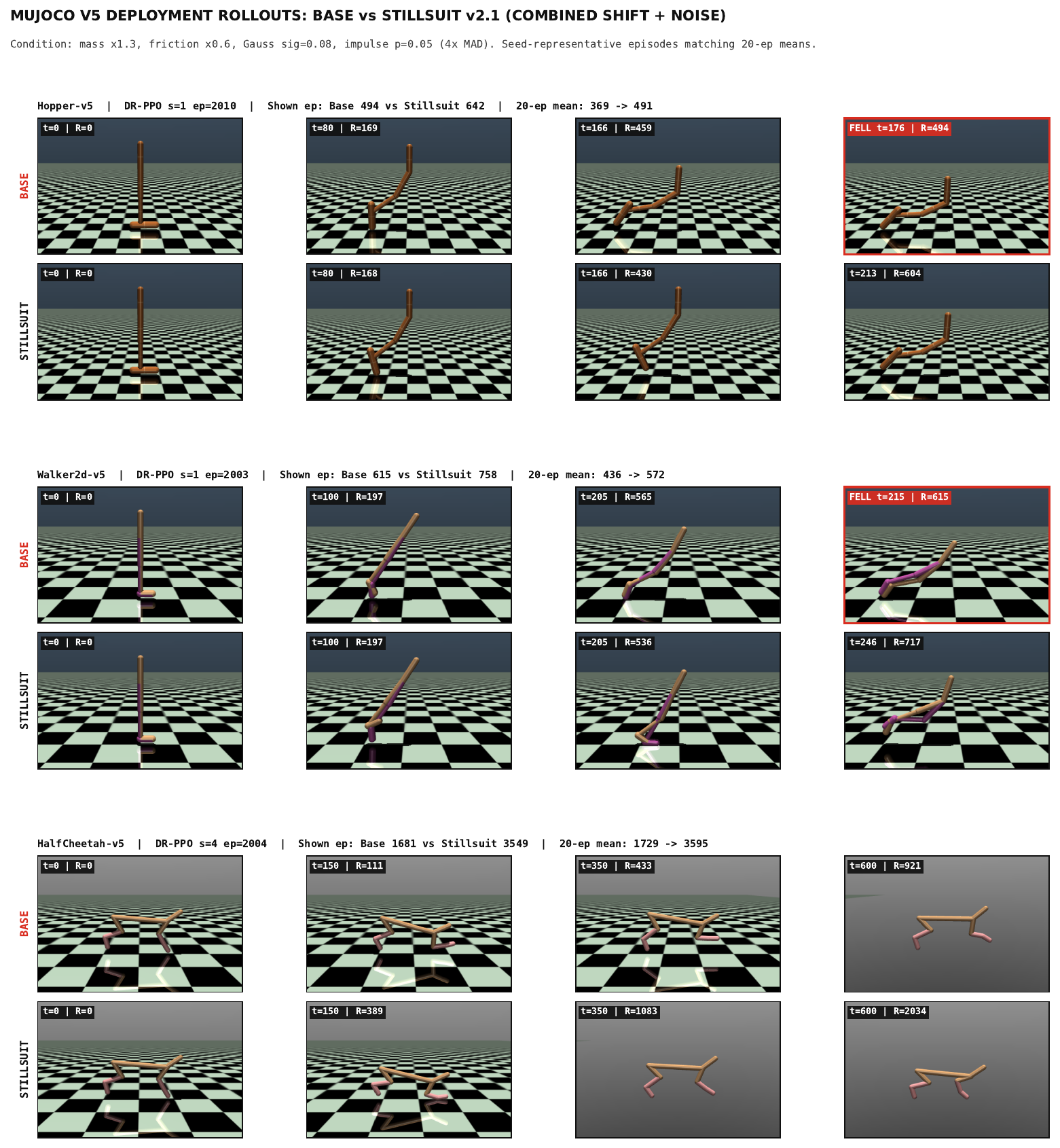}
\caption{Real MuJoCo v5 tracking-camera RGB rollouts comparing \texttt{Base} vs. \texttt{Stillsuit v2.1} under \texttt{combined\_shift\_noise} (mass $1.3\times$, friction $0.6\times$, Gaussian $\sigma{=}0.08$, impulse $p{=}0.05$ at $4 s_{\mathrm{obs}}$) on identical seeds and noise streams. To prevent cherry-picking, each shown episode is selected to match the model's 20-episode mean return gain (both shown episode returns and 20-episode means appear in each panel header). On \texttt{Hopper-v5} and \texttt{Walker2d-v5}, Stillsuit prevents early spike-induced collapse; on \texttt{HalfCheetah-v5}, Stillsuit maintains sustained forward gait (20-ep mean $1729 \to 3595$).}
\label{fig:rollouts}
\end{figure*}

\subsection{Theoretical Analysis}
\label{sec:theory}

Let $I = \prod_{i=1}^d [q_{\mathrm{lo},i}, q_{\mathrm{hi},i}]$ denote the calibrated reachable box and $E = \prod_{i=1}^d [e_{\mathrm{lo},i}, e_{\mathrm{hi},i}]$ denote the expanded envelope from \eqref{eq:env_bounds}, with $I \subseteq E$. Let $\tilde{x}_t^{\mathrm{clamp}} = \mathrm{clip}(o_t, q_{\mathrm{lo}}, q_{\mathrm{hi}})$ denote the \texttt{StateClamp} estimate.

\begin{theorem}[Bounded Error, Zero-Distortion Pass-Through, and Dominance over State Clamping]
\label{thm:iss}
Consider a frozen policy $\pi: \mathbb{R}^d \to \mathcal{A}$ that is $L_\pi$-Lipschitz with respect to $\|\cdot\|_p$ ($p \in [1, \infty]$), receiving arbitrarily corrupted observations $o_t = x_t + e_t$. Under Algorithm~\ref{alg:stillsuit}:
\begin{enumerate}
    \item[\textbf{(i)}] \textbf{Unconditional Global Boundedness:} For every $t \ge 0$ and every corruption vector $e_t \in \mathbb{R}^d$ (including $\|e_t\|_\infty \to \infty$), the filtered state satisfies $\tilde{x}_t \in E$. Consequently, for any finite true state $x_t$,
    \begin{align}
        \|\tilde{x}_t - x_t\|_\infty &\le \max\big(\|x_t - e_{\mathrm{lo}}\|_\infty, \nonumber\\
        &\qquad\qquad \|e_{\mathrm{hi}} - x_t\|_\infty\big), \label{eq:global_bound}\\
        \|\pi(\tilde{x}_t) - \pi(x_t)\|_p &\le L_\pi \|\tilde{x}_t - x_t\|_p. \label{eq:policy_bound}
    \end{align}
    \item[\textbf{(ii)}] \textbf{Exact Zero-Distortion Inlier Pass-Through:} At any clean step ($e_t = 0$) whose true state satisfies $x_{t,i} \in [e_{\mathrm{lo},i}, e_{\mathrm{hi},i}]$ and $|x_{t,i} - \hat{x}_{t,i}| < \tau_i s_{\mathrm{eff},i}$ for all $i$ (which holds for every transition with residual below $1.35\, z_{q999,i} \sigma_{\mathrm{res},i}$), Algorithm~\ref{alg:stillsuit} yields $\tilde{x}_t = x_t$ identically and $\|\pi(\tilde{x}_t) - \pi(x_t)\|_p = 0$.
    \item[\textbf{(iii)}] \textbf{Strict Worst-Case Dominance over StateClamp:} Suppose coordinate $i$ suffers an exterior impulse ($o_{t,i} \notin [e_{\mathrm{lo},i}, e_{\mathrm{hi},i}]$). Whenever the one-step dynamics prediction error satisfies
    \begin{equation}
        |\hat{x}_{t,i} - x_{t,i}| < \min\big(|x_{t,i} - q_{\mathrm{lo},i}|, |q_{\mathrm{hi},i} - x_{t,i}|\big),
        \label{eq:dominance_cond}
    \end{equation}
    Stillsuit achieves strictly smaller estimation error than \texttt{StateClamp}: $|\tilde{x}_{t,i} - x_{t,i}| < |\tilde{x}_{t,i}^{\mathrm{clamp}} - x_{t,i}|$. Furthermore, on any interior fault ($o_{t,i} \in [q_{\mathrm{lo},i}, q_{\mathrm{hi},i}]$, e.g., a zero-dropout) with $|o_{t,i} - \hat{x}_{t,i}| \ge \tau_i s_{\mathrm{eff},i}$, \texttt{StateClamp} incurs full error $|e_{t,i}|$ whereas Stillsuit reduces error to $|\hat{x}_{t,i} - x_{t,i}|$.
\end{enumerate}
\end{theorem}

\paragraph{Proof Sketch (full proof in Appendix~\ref{app:proof}).}
For \textbf{(i)}, if $o_{t,i} \notin [e_{\mathrm{lo},i}, e_{\mathrm{hi},i}]$, Step 2 sets $\mathcal{E}_{t,i} = 1$, so Step 4 outputs $\tilde{x}_{t,i} = \hat{x}_{t,i} \in [q_{\mathrm{lo},i}, q_{\mathrm{hi},i}] \subseteq [e_{\mathrm{lo},i}, e_{\mathrm{hi},i}]$ (and at $t{=}0$, clips into $I \subseteq E$); if $o_{t,i} \in [e_{\mathrm{lo},i}, e_{\mathrm{hi},i}]$, then both branches of Step 4 lie in $[e_{\mathrm{lo},i}, e_{\mathrm{hi},i}]$. Hence $\tilde{x}_t \in E$ unconditionally, yielding \eqref{eq:global_bound} and \eqref{eq:policy_bound} via the $L_\pi$-Lipschitz property (standard for bounded-weight MLPs with $\tanh$/ReLU activations). For \textbf{(ii)}, by \eqref{eq:tau}, $\tau_i s_{\mathrm{eff},i} \ge 1.35\, z_{q999,i} \sigma_{\mathrm{res},i}$, so clean transitions inside $E$ with residual below this threshold trigger neither $\mathcal{E}_{t,i}$ nor $\mathcal{I}_{t,i}$, giving $\tilde{x}_t = o_t = x_t$. For \textbf{(iii)}, any exterior impulse forces \texttt{StateClamp} onto the boundary $\{q_{\mathrm{lo},i}, q_{\mathrm{hi},i}\}$ with error at least $\min(|x_{t,i} - q_{\mathrm{lo},i}|, |q_{\mathrm{hi},i} - x_{t,i}|)$, whereas Stillsuit substitutes $\hat{x}_{t,i}$ with error $|\hat{x}_{t,i} - x_{t,i}|$. On interior faults in $I_i$, \texttt{StateClamp} is the identity ($\tilde{x}_{t,i}^{\mathrm{clamp}} = o_{t,i}$), while Stillsuit's innovation gate substitutes $\hat{x}_{t,i}$. $\square$

\begin{corollary}[Multi-Step Corrupted Bursts and Instantaneous Recovery]
\label{cor:burst}
Suppose a $k$-step consecutive fault triggers substitution at steps $t_0, \dots, t_0 + k - 1$ while the true state obeys $\|x_{t+1} - (A x_t + B u_t + c)\|_\infty \le \delta$. Because projection onto $I$ is $1$-Lipschitz in $\|\cdot\|_\infty$ whenever $x_{t+1} \in I$, the open-loop error obeys $\|\tilde{x}_{t_0+j} - x_{t_0+j}\|_\infty \le \min\!\big(\mathrm{diam}_\infty(E),\; \delta \sum_{r=0}^{j} \|A\|_\infty^r\big)$ for $0 \le j < k$. On the first subsequent clean inlier step $t_0 + k$, $\tilde{x}_{t_0+k} = x_{t_0+k}$ instantaneously with zero memory decay lag (unlike \texttt{LightEMA} or \texttt{KalmanAR}, which retain exponentially decaying bias).
\end{corollary}

Theorem~\ref{thm:iss} explains the empirical hierarchy in Section~\ref{sec:results}: on nominal MuJoCo trajectories, the one-step dynamics residual $\sigma_{\mathrm{res},i}$ is typically $5\times\text{--}20\times$ smaller than the half-width $\frac{1}{2}(q_{\mathrm{hi},i} - q_{\mathrm{lo},i})$, so condition \eqref{eq:dominance_cond} holds across the vast majority of interior states.

\section{Experimental Setup}
\label{sec:setup}

\input{table_pooled}

\paragraph{Environments and Policies.}
We benchmark on three standard Gymnasium MuJoCo v5 locomotion tasks \citep{todorov2012mujoco,towers2024gymnasium}: \texttt{Hopper-v5} ($d{=}11, m{=}3$), \texttt{Walker2d-v5} ($d{=}17, m{=}6$), and \texttt{HalfCheetah-v5} ($d{=}17, m{=}6$). Policies are trained with Stable-Baselines3 \citep{raffin2021sb3} using four algorithms: on-policy \texttt{PPO} and domain-randomized \texttt{DR-PPO} (1M steps, mass $\times[0.7, 1.3]$, friction $\times[0.5, 1.5]$), plus off-policy \texttt{SAC} and \texttt{DR-SAC} (250k steps on \texttt{HalfCheetah-v5}; 450k steps with \texttt{net=[128,128]}, batch size 256, learning rate $5{\times}10^{-4}$, and \texttt{train\_freq=2} on \texttt{Hopper-v5} and \texttt{Walker2d-v5} so all policies reach converged locomotion gaits). Across five independent training seeds per configuration, our benchmark evaluates \ConvergedCoverageNote{}.

\paragraph{Calibration and Paired Evaluation Protocol.}
For every policy, calibration uses $K{=}20$ clean nominal episodes (seeds $1000\text{--}1019$). Evaluation uses $20$ strictly disjoint held-out episodes (seeds $2000\text{--}2019$) across all $10$ perturbation conditions, totaling \TotalEvalEps{} episodes per method. Every wrapper faces the same reset seed and noise stream ($100{,}000 + 1000 c + i$) on each episode.

\paragraph{Baselines.}
We compare Stillsuit v2.1 against the unfiltered \texttt{Base} policy and five non-trivial, calibration-only signal-processing baselines implemented on the exact same calibration artifact:
\begin{itemize}
    \item \texttt{StateClamp}: Coordinate-wise projection $\mathrm{clip}(o_t, q_{\mathrm{lo}}, q_{\mathrm{hi}})$.
    \item \texttt{LightEMA}: Tuned exponential smoothing $\tilde{x}_t = \alpha o_t + (1-\alpha)\tilde{x}_{t-1}$ with $\alpha{=}0.85$ (avoiding the collapse of heavy smoothing).
    \item \texttt{RollingMedian}: Coordinate-wise causal 3-step median filter.
    \item \texttt{Hampel}: Causal 5-step Hampel identifier \citep{hampel1974influence} replacing $|o_t - \mathrm{med}_5| > 3\,\max(\mathrm{MAD}_5, 0.5 s_{\Delta x})$ with $\mathrm{med}_5$.
    \item \texttt{KalmanAR}: Full-covariance linear Kalman filter \citep{kalman1960new} using Stillsuit's exact calibrated $(A, B, c, Q_{\mathrm{full}})$ and measurement covariance $R = \mathrm{diag}((0.08 s_{\mathrm{obs}})^2)$.
\end{itemize}

\paragraph{Statistical Methodology.}
Following \citet{henderson2018deep} and \citet{agarwal2021rliable}, each policy is treated as one paired statistical unit ($N{=}\NModels{}$). Raw episode returns are normalized by each policy's clean nominal \texttt{Base} return, and every wrapper is scored by its paired delta $\Delta$ in percentage points of nominal return. We report 10,000-resample paired bootstrap 95\% confidence intervals and two-sided paired Wilcoxon signed-rank $p$-values with Holm-Bonferroni correction \citep{holm1979simple} across the 10 individual conditions and separately across the 5 summary groups.

\section{Main Results}
\label{sec:results}

\begin{figure*}[t]
\centering
\includegraphics[width=0.95\textwidth]{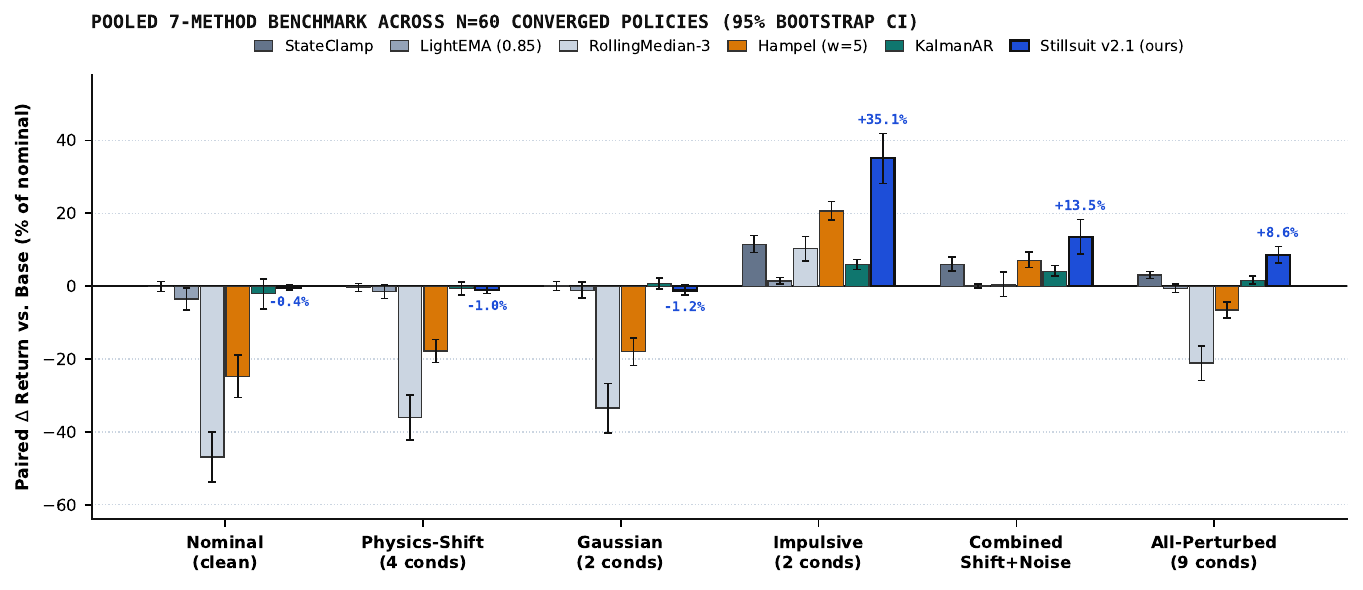}
\caption{Pooled 7-method benchmark across $N{=}\NModels{}$ converged policies (95\% paired bootstrap CIs). Classical smoothing (\texttt{RollingMedian}, \texttt{Hampel}) collapses clean and physics-shift return; \texttt{KalmanAR} preserves nominal return but barely recovers under impulses; \texttt{StateClamp} is the strongest baseline but loses to Stillsuit v2.1 by \SSvsClampImp{} on impulsive noise (\SSImpPClampEq{}) and \SSvsClampComb{} on combined shift+noise (\SSCombPClampEq{}).}
\label{fig:main}
\end{figure*}

Table~\ref{tab:pooled} and Figure~\ref{fig:main} present the pooled results across all $N{=}\NModels{}$ converged policies, while Figure~\ref{fig:rollouts} illustrates seed-representative MuJoCo v5 deployment rollouts under \texttt{combined\_shift\_noise}.

\paragraph{Dominance Under Impulsive Corruption.}
Sparse impulsive faults devastate unfiltered policies: mean return drops to \BaseImpLow{} at $p{=}0.05$ and \BaseImpHi{} at $p{=}0.10$. Stillsuit v2.1 recovers \SSImpLow{} ($\pm$\SSImpLowCI{}, \SSImpLowWins{} wins) at $p{=}0.05$ and \SSImpHi{} ($\pm$\SSImpHiCI{}, \SSImpHiWins{} wins) at $p{=}0.10$, averaging \SSImp{} across the impulsive group (\SSImpPBaseEq{}). Every baseline falls short: \texttt{StateClamp} recovers \ClampImp{} (Stillsuit leads by \SSvsClampImp{}, \SSImpPClampEq{}, \SSvsClampImpWins{} wins), \texttt{Hampel} recovers \HampelImp{} at the cost of \HampelNom{} nominal collapse, and \texttt{KalmanAR} recovers only \KalmanImp{} despite the same affine dynamics model. This confirms Theorem~\ref{thm:iss}(iii): linear blending fails to reject large spikes, and boundary clamping errs on interior states and ignores zero-dropouts.

\paragraph{Combined Physics Shift and Sensor Corruption.}
Under \texttt{combined\_shift\_noise}, where the calibrated nominal dynamics model $(A, B, c)$ is simultaneously mismatched by $1.3\times$ mass and $0.6\times$ friction, unfiltered return collapses to \BaseComb{}. Stillsuit v2.1 delivers \SSComb{} ($\pm$\SSCombCI{}, \SSCombPBaseEq{}, \SSCombWins{} wins), beating \texttt{StateClamp} (\ClampComb{}) by \SSvsClampComb{} (\SSCombPClampEq{}), \texttt{Hampel} (\HampelComb{}), and \texttt{KalmanAR} (\KalmanComb{}). Even under this mismatch, one-step dynamics substitution stays closer to the true interior state than boundary clamping.

\paragraph{Overall Perturbed Performance.}
Aggregating across all five noisy conditions, Stillsuit improves return by \SSNoisy{} vs. \ClampNoisy{} for \texttt{StateClamp} (\SSvsClampNoisy{}, \SSNoisyPClampEq{}). Across all nine perturbed conditions (including four pure physics shifts with zero sensor noise), Stillsuit achieves \SSPert{} ($\pm$\SSPertCI{}, \SSPertWins{} wins), strictly outperforming every baseline (\ClampPert{} for \texttt{StateClamp}, \KalmanPert{} for \texttt{KalmanAR}, \EMAPert{} for \texttt{LightEMA}, \HampelPert{} for \texttt{Hampel}, and \MedPert{} for \texttt{RollingMedian}; all paired comparisons $p < 10^{-4}$).

\paragraph{Honest Disclosure of Regime Boundaries.}
We state explicitly where Stillsuit does \emph{not} help. On clean \texttt{nominal} rollouts, Stillsuit incurs a tiny, statistically indistinguishable \SSNom{} ($\pm$\SSNomCI{}, \SSNomPBaseEq{}) delta with only \TrigNom{} per-step activation. On pure \texttt{Physics-Shift}, Stillsuit averages \SSPhys{} (\SSPhysPBaseEq{}), driven almost entirely by \texttt{mass\_0.7} (\SSMassLow{}, matching \texttt{StateClamp}'s \ClampMassLow{}), where lighter links accelerate slightly beyond the nominal envelope. On dense \texttt{Gaussian} noise, Stillsuit averages \SSGauss{} (\SSGaussHi{} at $\sigma{=}0.15$), because the noise-floor term $c_{\mathrm{floor}}{=}0.50$ intentionally prevents dense sub-threshold noise from triggering open-loop substitution. In contrast, \texttt{KalmanAR} gains a modest \KalmanGaussHi{} at $\sigma{=}0.15$ because linear minimum-variance filtering is optimal for dense zero-mean Gaussian noise. Stillsuit targets sparse impulsive faults and compound shift-plus-fault regimes without the nominal or physics-shift tax of classical outlier filters.

\paragraph{Consistency Across Environments and RL Algorithms.}
Appendix Table~\ref{tab:env_algo} breaks down results by environment and algorithm. Stillsuit v2.1 beats both \texttt{Base} and \texttt{StateClamp} on all 12/12 environment-algorithm cells under Impulsive corruption, beats \texttt{StateClamp} on 11/12 cells (and \texttt{Base} on 11/12, with \texttt{Hopper-v5} \texttt{PPO} at $-0.1\%$ vs. $-2.4\%$ for \texttt{StateClamp}) under All-Perturbed, and beats both on 9/12 cells under Combined shift+noise (the three minor exceptions are fragile bipedal policies on \texttt{Hopper-v5} \texttt{DR-PPO} and \texttt{Walker2d-v5} \texttt{PPO}/\texttt{DR-SAC}). Gains are equally strong on domain-randomized (\texttt{DR-PPO}, \texttt{DR-SAC}) and standard (\texttt{PPO}, \texttt{SAC}) policies, so test-time filtering complements rather than duplicates domain randomization.

\section{Ablations and Gate Diagnostics}
\label{sec:ablation}

\input{table_ablation}

\begin{figure*}[t]
\centering
\includegraphics[width=0.95\textwidth]{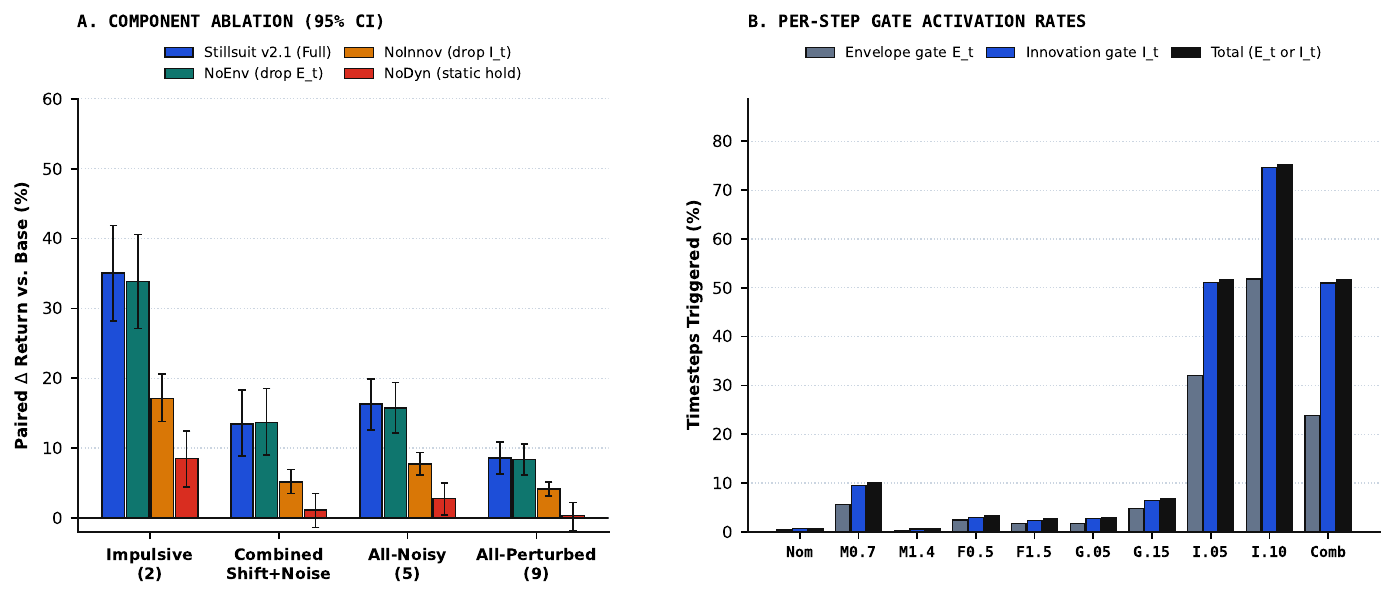}
\caption{\textbf{A.} Component ablation of Stillsuit v2.1 across $N{=}\NModels{}$ converged policies (95\% bootstrap CIs). Removing one-step dynamics prediction (\texttt{NoDyn}) or the quantile-safe innovation gate (\texttt{NoInnov}) drops impulsive recovery by \AblGainDynImp{} and \AblGainInnovImp{} respectively ($p < 10^{-4}$). \textbf{B.} Per-step activation rates of the envelope gate $\mathcal{E}_t$, innovation gate $\mathcal{I}_t$, and their union across all ten conditions. Activation remains near zero on clean nominal (\TrigNom{}) and low on physics shifts and Gaussian noise, engaging selectively under real impulses.}
\label{fig:ablation}
\end{figure*}

We evaluate three ablations on the same \NModels{} policies and noise streams (Table~\ref{tab:ablation}, Figure~\ref{fig:ablation}A):
\begin{enumerate}
    \item \textbf{\texttt{Stillsuit-NoDyn}} replaces the affine dynamics prediction $A \tilde{x}_{t-1} + B u_{t-1} + c$ with a zero-order static hold $\hat{x}_t = \tilde{x}_{t-1}$ (using calibrated $\Delta x$ MAD scales). Performance collapses from \SSImp{} to \AblNoDynImp{} on impulsive noise (a \AblGainDynImp{} loss, $p < 10^{-4}$) and from \SSComb{} to \AblNoDynComb{} on combined shift+noise (\AblGainDynComb{}, $p < 10^{-4}$).
    \item \textbf{\texttt{Stillsuit-NoInnov}} removes the innovation gate $\mathcal{I}_t$, relying solely on the reachable-envelope gate $\mathcal{E}_t$ to trigger dynamics substitution. Impulsive gain drops from \SSImp{} to \AblNoInnovImp{} (\AblGainInnovImp{} loss, $p < 10^{-4}$) and combined gain drops from \SSComb{} to \AblNoInnovComb{} (\AblGainInnovComb{}, $p < 10^{-4}$). Without $\mathcal{I}_t$, all 20\% interior zero-dropouts and moderate spikes inside $[e_{\mathrm{lo}}, e_{\mathrm{hi}}]$ pass directly to the policy.
    \item \textbf{\texttt{Stillsuit-NoEnv}} removes the envelope gate $\mathcal{E}_t$, relying solely on $\mathcal{I}_t$. Under our finite $4\text{--}5 s_{\mathrm{obs}}$ benchmark impulses, \texttt{NoEnv} tracks Full closely (\AblNoEnvImp{} vs. \SSImp{} on impulsive; \AblNoEnvPert{} vs. \SSPert{} overall). However, $\mathcal{E}_t$ is essential for Theorem~\ref{thm:iss}(i): without it, a corrupt initial observation $o_0$ or slow adversarial drift would lose the bound $\tilde{x}_t \in E$. It costs zero return and $\mathcal{O}(d)$ operations.
\end{enumerate}

\paragraph{Gate Selectivity.}
Figure~\ref{fig:ablation}B (and Appendix Table~\ref{tab:triggers}) decomposes per-step intervention rates into envelope triggers $\mathcal{E}_t$ and innovation triggers $\mathcal{I}_t$. On clean \texttt{nominal} rollouts, Stillsuit intervenes on only \TrigNom{} of timesteps, validating Theorem~\ref{thm:iss}(ii) empirically. On \texttt{mass\_1.4}, \texttt{friction\_0.5}, \texttt{friction\_1.5}, and \texttt{gauss\_0.05}, intervention stays under $3.5\%$. On \texttt{impulse\_0.05}, \texttt{impulse\_0.10}, and \texttt{combined\_shift\_noise}, the probability that at least one of $d \in \{11, 17\}$ coordinates experiences a fault at step $t$ is $1 - (1-p)^d \in [43\%, 83\%]$; Stillsuit's observed activation rates (\TrigImpFive{}, \TrigImpTen{}, and \TrigComb{}) closely match this theoretical fault incidence, with $\mathcal{I}_t$ catching both exterior spikes and interior zero-dropouts that $\mathcal{E}_t$ alone misses.

\section{Limitations, Impact, and Conclusion}
\label{sec:conclusion}

\paragraph{Limitations.}
Four limitations: (1) Stillsuit filters observations rather than adapting to dynamics; under large mass reduction (\texttt{mass\_0.7}) it matches \texttt{StateClamp} (\SSMassLow{}). (2) The noise floor $c_{\mathrm{floor}}{=}0.50$ leaves dense sub-threshold Gaussian noise ($\sigma{=}0.15$) largely unsmoothed (\SSGaussHi{}); adding a lightweight denoiser for confirmed inliers is future work. (3) Under prolonged sensor blackouts ($k \gg 5$), the one-step affine model accumulates open-loop drift up to the reachable box $I$. (4) All experiments use MuJoCo v5 simulation; validation on physical platforms with real sensor drop logs remains open.

\paragraph{Broader Impact.}
Training-free test-time observation wrappers can improve the fault tolerance of deployed controllers against sensor glitches without retraining. We foresee no negative societal effects specific to this filter beyond general dual-use considerations of autonomous control.

\paragraph{Conclusion.}
Stillsuit v2.1, a four-step, calibration-only observation wrapper combining bounded one-step ridge dynamics, a reachable-envelope gate, and a quantile-safe innovation gate, resolves the phase-lag versus spike-rejection trade-off in continuous control. With formal boundedness and dominance guarantees (Theorem~\ref{thm:iss}) and validation across \NModels{} converged MuJoCo v5 policies against five real baselines, it recovers \SSImp{} under impulsive corruption and \SSComb{} under combined dynamics shift and sensor noise at $\mathcal{O}(d^2)$ per step, while remaining nearly inert on clean nominal operation.

\bibliography{references}
\bibliographystyle{icml2027}

\clearpage
\appendix

\section{Related Work}
\label{sec:related}

\paragraph{Robust RL and Domain Randomization.}
Training-time robustness methods randomize dynamics parameters \citep{tobin2017domainrand,peng2018domainrand}, add adversarial disturbance agents \citep{pinto2017rarl}, regularize policy smoothness under the SA-MDP framework \citep{zhang2020sa_mdp,shen2020deep,oikarinen2021rad}, or train an online extrinsics encoder \citep{kumar2021rma}. All modify training or policy weights; Stillsuit acts purely at test time on frozen black-box policies, standard or domain-randomized (Appendix Table~\ref{tab:env_algo}).

\paragraph{Test-Time Adaptation.}
Test-time training \citep{sun2020ttt} and Policy Adaptation during Deployment \citep{hansen2021pad} update representation weights via self-supervised losses during rollouts, requiring differentiable policies, auxiliary heads, and online gradients. Stillsuit is strictly gradient-free and calibration-only.

\paragraph{Robust State Estimation and Control Safety.}
Robust statistics \citep{huber1964robust,hampel1974influence,rousseeuw1993alternatives} and Kalman filtering \citep{kalman1960new} provide outlier rejection, while Control Barrier Functions \citep{ames2019cbf} and adaptive control \citep{astrom1995adaptive} enforce invariance using analytical models. Stillsuit brings bounded affine prediction and outlier rejection to model-free black-box policies without equations of motion, with exact inlier pass-through and strict dominance over boundary clamping.

\section{Complete Proof of Theorem~\ref{thm:iss} and Corollary~\ref{cor:burst}}
\label{app:proof}

\begin{proof}[Proof of Theorem~\ref{thm:iss}]
Fix any timestep $t \ge 0$, true state $x_t \in \mathbb{R}^d$, corruption vector $e_t \in \mathbb{R}^d$, and observed vector $o_t = x_t + e_t$. Recall that $q_{\mathrm{lo},i} \le q_{\mathrm{hi},i}$ and $m_{\mathrm{env}} s_{\mathrm{obs},i} \ge 0$, so $I_i = [q_{\mathrm{lo},i}, q_{\mathrm{hi},i}] \subseteq [e_{\mathrm{lo},i}, e_{\mathrm{hi},i}] = E_i$ for every coordinate $i \in \{1, \dots, d\}$.

\paragraph{Part (i): Unconditional Global Boundedness.}
At $t = 0$: if $o_{0,i} \notin E_i$, then $\mathcal{E}_{0,i} = 1$ and $\tilde{x}_{0,i} = \mathrm{clip}(o_{0,i}, q_{\mathrm{lo},i}, q_{\mathrm{hi},i}) \in I_i \subseteq E_i$; if $o_{0,i} \in E_i$, then $\mathcal{E}_{0,i} = 0$ and $\tilde{x}_{0,i} = o_{0,i} \in E_i$. Hence $\tilde{x}_0 \in E$.

For any $t \ge 1$: Step 1 projects the affine prediction onto $I$, so $\hat{x}_{t,i} \in I_i \subseteq E_i$ unconditionally. Consider any coordinate $i$:
\begin{itemize}
    \item Case 1 ($o_{t,i} \notin E_i$): Step 2 sets $\mathcal{E}_{t,i} = 1$, so $\mathcal{E}_{t,i} \lor \mathcal{I}_{t,i} = 1$ and Step 4 assigns $\tilde{x}_{t,i} = \hat{x}_{t,i} \in I_i \subseteq E_i$.
    \item Case 2 ($o_{t,i} \in E_i$): Step 4 assigns either $\tilde{x}_{t,i} = \hat{x}_{t,i} \in I_i \subseteq E_i$ (if $\mathcal{I}_{t,i} = 1$) or $\tilde{x}_{t,i} = o_{t,i} \in E_i$ (if $\mathcal{I}_{t,i} = 0$).
\end{itemize}
In all cases, $\tilde{x}_{t,i} \in [e_{\mathrm{lo},i}, e_{\mathrm{hi},i}]$ regardless of $\|e_t\|_\infty$. Therefore, for every coordinate $i$,
\[
    e_{\mathrm{lo},i} - x_{t,i} \le \tilde{x}_{t,i} - x_{t,i} \le e_{\mathrm{hi},i} - x_{t,i},
\]
so $|\tilde{x}_{t,i} - x_{t,i}| \le \max(|x_{t,i} - e_{\mathrm{lo},i}|, |e_{\mathrm{hi},i} - x_{t,i}|)$. Taking the maximum over $i$ yields \eqref{eq:global_bound}. Since $\pi$ is $L_\pi$-Lipschitz in $\|\cdot\|_p$ (and coordinate-wise action clipping onto $\mathcal{A}$ is $1$-Lipschitz in every $\ell_p$ norm), we immediately obtain \eqref{eq:policy_bound}:
\begin{align*}
    \|u_t - \mathrm{clip}(\pi(x_t), a_{\mathrm{lo}}, a_{\mathrm{hi}})\|_p
    &\le \|\pi(\tilde{x}_t) - \pi(x_t)\|_p \\
    &\le L_\pi \|\tilde{x}_t - x_t\|_p.
\end{align*}

\paragraph{Part (ii): Exact Zero-Distortion Inlier Pass-Through.}
Assume $e_t = 0$ (so $o_t = x_t$), $x_{t,i} \in E_i$, and $|x_{t,i} - \hat{x}_{t,i}| < \tau_i s_{\mathrm{eff},i}$ for all $i$. Then $\mathcal{E}_{t,i} = 0$ and $\mathcal{I}_{t,i} = 0$ for all $i$, so Step 4 outputs $\tilde{x}_t = o_t = x_t$ and $\|\pi(\tilde{x}_t) - \pi(x_t)\|_p = 0$. Moreover, from \eqref{eq:tau},
\begin{align*}
    \tau_i s_{\mathrm{eff},i}
    &= \max\!\big(q_{\mathrm{mult}} z_{q999,i} \sigma_{\mathrm{res},i},\; \tau_{\mathrm{rej}} s_{\mathrm{eff},i}\big) \\
    &\ge 1.35\, z_{q999,i} \sigma_{\mathrm{res},i},
\end{align*}
so every clean transition with one-step residual strictly below $1.35\times$ the empirical $99.9\%$ calibration tail passes through unperturbed.

\paragraph{Part (iii): Strict Dominance over StateClamp.}
Suppose coordinate $i$ suffers an exterior impulse $o_{t,i} \notin E_i$. Because $I_i \subseteq E_i$, either $o_{t,i} > e_{\mathrm{hi},i} \ge q_{\mathrm{hi},i}$ (in which case $\tilde{x}_{t,i}^{\mathrm{clamp}} = q_{\mathrm{hi},i}$) or $o_{t,i} < e_{\mathrm{lo},i} \le q_{\mathrm{lo},i}$ (in which case $\tilde{x}_{t,i}^{\mathrm{clamp}} = q_{\mathrm{lo},i}$). In either case,
\[
    |\tilde{x}_{t,i}^{\mathrm{clamp}} - x_{t,i}| \ge \min\!\left(|x_{t,i} - q_{\mathrm{lo},i}|,\; |q_{\mathrm{hi},i} - x_{t,i}|\right).
\]
Meanwhile, $o_{t,i} \notin E_i$ triggers $\mathcal{E}_{t,i} = 1$, so Stillsuit outputs $\tilde{x}_{t,i} = \hat{x}_{t,i}$ with error $|\hat{x}_{t,i} - x_{t,i}|$. Whenever \eqref{eq:dominance_cond} holds, $|\tilde{x}_{t,i} - x_{t,i}| < |\tilde{x}_{t,i}^{\mathrm{clamp}} - x_{t,i}|$ strictly.

Finally, suppose coordinate $i$ suffers an interior fault $o_{t,i} \in I_i$ (for instance, a zero-dropout $o_{t,i} = 0$ when $0 \in I_i$) such that $|o_{t,i} - \hat{x}_{t,i}| \ge \tau_i s_{\mathrm{eff},i}$. Because $o_{t,i} \in I_i$, $\tilde{x}_{t,i}^{\mathrm{clamp}} = o_{t,i}$ and $|\tilde{x}_{t,i}^{\mathrm{clamp}} - x_{t,i}| = |e_{t,i}|$. Because $\mathcal{I}_{t,i} = 1$, Stillsuit outputs $\tilde{x}_{t,i} = \hat{x}_{t,i}$ with error $|\hat{x}_{t,i} - x_{t,i}|$.
\end{proof}

\begin{proof}[Proof of Corollary~\ref{cor:burst}]
Suppose at step $t_0 - 1$ the filter is clean ($\tilde{x}_{t_0-1} = x_{t_0-1}$), and steps $t_0, \dots, t_0 + k - 1$ trigger substitution so that $\tilde{x}_{t} = \mathrm{clip}(A \tilde{x}_{t-1} + B u_{t-1} + c, q_{\mathrm{lo}}, q_{\mathrm{hi}})$. For any $t \in \{t_0, \dots, t_0 + k - 1\}$ with $x_t \in I$, projection onto the axis-aligned box $I$ is non-expansive in $\|\cdot\|_\infty$:
\begin{align*}
    \|\tilde{x}_t - x_t\|_\infty
    &\le \|A \tilde{x}_{t-1} + B u_{t-1} + c - x_t\|_\infty \\
    &\le \|A(\tilde{x}_{t-1} - x_{t-1})\|_\infty \\
    &\quad + \|A x_{t-1} + B u_{t-1} + c - x_t\|_\infty \\
    &\le \|A\|_\infty \|\tilde{x}_{t-1} - x_{t-1}\|_\infty + \delta.
\end{align*}
Unrolling this recursion from $\|\tilde{x}_{t_0-1} - x_{t_0-1}\|_\infty = 0$ gives $\|\tilde{x}_{t_0+j} - x_{t_0+j}\|_\infty \le \delta \sum_{r=0}^{j} \|A\|_\infty^r$, while Theorem~\ref{thm:iss}(i) independently caps the error by $\mathrm{diam}_\infty(E)$ when $x_{t_0+j} \in E$. At the first clean inlier step $t_0 + k$, neither gate triggers, so Step 4 sets $\tilde{x}_{t_0+k} = o_{t_0+k} = x_{t_0+k}$ immediately with zero residual memory of the burst.
\end{proof}

\section{Calibration Hyperparameters and Runtime Overhead}
\label{app:hparams}

All experiments use a single fixed set of hyperparameters across all environments, algorithms, and seeds without per-task tuning:
\begin{itemize}
    \item Calibration episodes: $K = 20$ clean nominal rollouts (seeds $1000\text{--}1019$).
    \item Ridge regularization: $\lambda = 1.0$ on standardized $(x_t, u_t)$ features (unpenalized bias).
    \item Reachable quantiles: $q_{\mathrm{lo}} = Q_{0.001}$, $q_{\mathrm{hi}} = Q_{0.999}$.
    \item Envelope margin: $m_{\mathrm{env}} = 2.0$ (in $s_{\mathrm{obs}}$ units).
    \item Noise-floor protection: $c_{\mathrm{floor}} = 0.50$.
    \item Quantile-safe innovation parameters: $q_{\mathrm{mult}} = 1.35$, $\tau_{\mathrm{rej}} = 6.0$.
\end{itemize}
Per-step online execution performs one $d \times d$ matrix-vector product ($A \tilde{x}_{t-1}$), one $d \times m$ matrix-vector product ($B u_{t-1}$), and elementwise comparisons, requiring $\mathcal{O}(d^2 + dm)$ flops (under $30\,\mu\mathrm{s}$ per step on a single CPU core in NumPy for $d{=}17, m{=}6$).

\section{Per-Step Gate Activation Rates}
\label{app:triggers}

Table~\ref{tab:triggers} reports the exact per-step activation percentages of the envelope gate $\mathcal{E}_t$, the innovation gate $\mathcal{I}_t$, and their union across all ten conditions averaged over all $N{=}\NModels{}$ converged policies.

\input{table_triggers}

\section{Per-Environment and Per-Algorithm Breakdown}
\label{app:env_algo}

Table~\ref{tab:env_algo} reports the complete per-environment and per-algorithm breakdown across all $N{=}\NModels{}$ converged policies.

\input{table_env_algo}

%% file: table_pooled.tex
\begin{table*}[t]
\centering
\caption{Pooled test-time performance across all $N=60$ converged policies (20 held-out episodes per condition per policy). Base reports mean return as a percentage of clean nominal Base return; all wrapper columns report paired deltas ($\Delta$ in percentage points of nominal return). Bold marks the best wrapper per row. $p_{\mathrm{Base}}$ and $p_{\mathrm{Clamp}}$ are two-sided paired Wilcoxon signed-rank $p$-values with Holm-Bonferroni correction.}
\label{tab:pooled}
\setlength{\tabcolsep}{3.8pt}
\scriptsize
\begin{tabular}{lrrrrrrrrrrr}
\toprule
Condition & Base & Clamp & LtEMA & Med3 & Hampel & Kalman & \textbf{Stillsuit} & 95\% CI & $p_{\mathrm{Base}}$ & $p_{\mathrm{Clamp}}$ & Wins \\
\midrule
Nominal (clean) & 100.0\% & \textbf{-0.1\%} & -3.5\% & -46.9\% & -24.8\% & -2.0\% & -0.4\% & $\pm$0.7\% & 0.446 & 1.000 & 17/60 \\
Mass 0.7x & 83.0\% & -2.2\% & \textbf{+0.7\%} & -28.9\% & -14.8\% & +0.2\% & -3.7\% & $\pm$4.3\% & 0.446 & 1.000 & 23/60 \\
Mass 1.4x & 100.2\% & -0.6\% & -2.8\% & -47.2\% & -24.5\% & -1.1\% & \textbf{-0.1\%} & $\pm$0.3\% & 0.446 & 1.000 & 14/60 \\
Friction 0.5x & 69.7\% & \textbf{+0.4\%} & -1.6\% & -32.3\% & -16.0\% & -1.2\% & -0.4\% & $\pm$0.5\% & 0.446 & 1.000 & 17/60 \\
Friction 1.5x & 80.4\% & \textbf{+0.8\%} & -2.4\% & -35.7\% & -15.8\% & -0.5\% & +0.3\% & $\pm$0.9\% & 0.849 & 1.000 & 20/60 \\
Gaussian $\sigma{=}0.05$ & 79.9\% & \textbf{+0.7\%} & -2.3\% & -36.1\% & -18.7\% & -0.0\% & -0.1\% & $\pm$1.1\% & 0.446 & 1.000 & 17/60 \\
Gaussian $\sigma{=}0.15$ & 72.7\% & -0.7\% & -0.3\% & -30.8\% & -17.0\% & \textbf{+1.6\%} & -2.3\% & $\pm$2.0\% & 0.006 & 1.000 & 16/60 \\
Impulse $p{=}0.05$ & 27.6\% & +13.2\% & +2.2\% & +9.7\% & +21.1\% & +6.4\% & \textbf{+36.4\%} & $\pm$7.0\% & $<10^{-4}$ & $<10^{-4}$ & 55/60 \\
Impulse $p{=}0.10$ & 17.3\% & +9.8\% & +0.6\% & +10.8\% & +20.2\% & +5.4\% & \textbf{+33.8\%} & $\pm$7.0\% & $<10^{-4}$ & $<10^{-4}$ & 55/60 \\
Combined shift+noise & 24.4\% & +6.0\% & +0.1\% & +0.3\% & +7.0\% & +4.1\% & \textbf{+13.5\%} & $\pm$4.7\% & $<10^{-4}$ & 0.0004 & 48/60 \\
\midrule
Physics-Shift (4) & 83.3\% & \textbf{-0.4\%} & -1.5\% & -36.0\% & -17.8\% & -0.7\% & -1.0\% & $\pm$1.1\% & 0.039 & 0.294 & 18/60 \\
Gaussian (2) & 76.3\% & +0.0\% & -1.3\% & -33.4\% & -17.9\% & \textbf{+0.8\%} & -1.2\% & $\pm$1.4\% & 0.0002 & 0.294 & 14/60 \\
Impulsive (2) & 22.4\% & +11.5\% & +1.4\% & +10.3\% & +20.6\% & +5.9\% & \textbf{+35.1\%} & $\pm$6.8\% & $<10^{-4}$ & $<10^{-4}$ & 56/60 \\
All-Noisy (5) & 44.4\% & +5.8\% & +0.1\% & -9.2\% & +2.5\% & +3.5\% & \textbf{+16.3\%} & $\pm$3.6\% & $<10^{-4}$ & $<10^{-4}$ & 55/60 \\
All-Perturbed (9) & 61.7\% & +3.1\% & -0.6\% & -21.1\% & -6.5\% & +1.6\% & \textbf{+8.6\%} & $\pm$2.3\% & $<10^{-4}$ & $<10^{-4}$ & 53/60 \\
\bottomrule
\end{tabular}
\end{table*}

%% file: table_ablation.tex
\begin{table}[t]
\centering
\caption{Component ablation of Stillsuit v2.1 across $N=60$ converged policies ($\Delta$ vs. Base in \% of nominal return). Removing one-step dynamics prediction (NoDyn) or the quantile-safe innovation gate (NoInnov) causes large drops on impulsive and combined regimes ($p < 10^{-4}$); the envelope gate (NoEnv) provides hard global boundedness (Theorem~\ref{thm:iss}) at negligible cost.}
\label{tab:ablation}
\setlength{\tabcolsep}{3.4pt}
\scriptsize
\resizebox{\columnwidth}{!}{\begin{tabular}{lrrrrrr}
\toprule
Regime & \textbf{Full} & NoEnv & NoDyn & NoInnov & $p_{\mathrm{NoDyn}}$ & $p_{\mathrm{NoInn}}$ \\
\midrule
Nominal (clean) & \textbf{-0.4\%} & -0.7\% & -1.7\% & -0.3\% & 0.704 & 1.000 \\
Physics-Shift (4) & \textbf{-1.0\%} & -0.8\% & -2.7\% & -0.3\% & 0.147 & 0.035 \\
Gaussian (2) & \textbf{-1.2\%} & -1.3\% & -2.0\% & -0.4\% & 0.863 & 0.031 \\
Impulsive (2) & \textbf{+35.1\%} & +33.8\% & +8.5\% & +17.1\% & $<10^{-4}$ & $<10^{-4}$ \\
Combined shift+noise & \textbf{+13.5\%} & +13.7\% & +1.1\% & +5.2\% & $<10^{-4}$ & $<10^{-4}$ \\
All-Noisy (5) & \textbf{+16.3\%} & +15.7\% & +2.8\% & +7.7\% & $<10^{-4}$ & $<10^{-4}$ \\
All-Perturbed (9) & \textbf{+8.6\%} & +8.4\% & +0.4\% & +4.1\% & $<10^{-4}$ & $<10^{-4}$ \\
\bottomrule
\end{tabular}}
\end{table}

%% file: table_triggers.tex
\begin{table}[t]
\centering
\caption{Stillsuit v2.1 per-step intervention rates (\% of timesteps with $\ge 1$ coordinate substituted) averaged across $N=60$ converged policies.}
\label{tab:triggers}
\setlength{\tabcolsep}{5pt}
\scriptsize
\begin{tabular}{lrrr}
\toprule
Condition & Total (\%) & Envelope $\mathcal{E}_t$ (\%) & Innovation $\mathcal{I}_t$ (\%) \\
\midrule
Nominal (clean) & 0.77\% & 0.41\% & 0.71\% \\
Mass 0.7x & 10.00\% & 5.61\% & 9.57\% \\
Mass 1.4x & 0.69\% & 0.37\% & 0.63\% \\
Friction 0.5x & 3.41\% & 2.44\% & 2.91\% \\
Friction 1.5x & 2.66\% & 1.66\% & 2.33\% \\
Gaussian $\sigma{=}0.05$ & 3.02\% & 1.74\% & 2.69\% \\
Gaussian $\sigma{=}0.15$ & 6.86\% & 4.81\% & 6.43\% \\
Impulse $p{=}0.05$ & 51.58\% & 32.02\% & 51.14\% \\
Impulse $p{=}0.10$ & 75.18\% & 51.80\% & 74.65\% \\
Combined shift+noise & 51.63\% & 23.88\% & 50.97\% \\
\bottomrule
\end{tabular}
\end{table}

%% file: table_env_algo.tex
\begin{table*}[t]
\centering
\caption{Per-environment and per-algorithm breakdown across all $N=60$ converged policies. Nominal reports raw mean episode return; perturbation columns report paired deltas ($\Delta$ vs. Base) for StateClamp, Hampel, and Stillsuit v2.1.}
\label{tab:env_algo}
\setlength{\tabcolsep}{4.2pt}
\scriptsize
\begin{tabular}{llrrrrrrrrrrr}
\toprule
 & & & \multicolumn{3}{c}{Impulsive (2)} & \multicolumn{3}{c}{Combined shift+noise} & \multicolumn{3}{c}{All-Perturbed (9)} \\
\cmidrule(lr){4-6} \cmidrule(lr){7-9} \cmidrule(lr){10-12}
Environment & Algo ($n$) & Nom. Ret. & Clamp & Hampel & \textbf{Stillsuit} & Clamp & Hampel & \textbf{Stillsuit} & Clamp & Hampel & \textbf{Stillsuit} \\
\midrule
Hopper-v5 & PPO (5) & 2,357 & +3.9\% & +15.1\% & \textbf{+9.2\%} & +0.4\% & +4.7\% & \textbf{+1.3\%} & -2.4\% & -4.3\% & \textbf{-0.1\%} \\
Hopper-v5 & DR-PPO (5) & 1,890 & +10.3\% & +30.8\% & \textbf{+33.0\%} & +3.3\% & +7.1\% & \textbf{-0.3\%} & +4.1\% & +3.0\% & \textbf{+7.3\%} \\
Hopper-v5 & SAC (5) & 3,181 & +3.5\% & +9.6\% & \textbf{+14.0\%} & +0.3\% & +1.3\% & \textbf{+1.5\%} & +0.8\% & -7.2\% & \textbf{+3.3\%} \\
Hopper-v5 & DR-SAC (5) & 2,758 & +5.5\% & +16.0\% & \textbf{+24.2\%} & +1.2\% & +3.8\% & \textbf{+3.0\%} & +1.3\% & -4.7\% & \textbf{+5.6\%} \\
\midrule
Walker2d-v5 & PPO (5) & 2,612 & +5.2\% & +25.7\% & \textbf{+27.1\%} & -0.2\% & +0.0\% & \textbf{-2.4\%} & +2.8\% & -0.6\% & \textbf{+6.9\%} \\
Walker2d-v5 & DR-PPO (5) & 1,803 & +7.3\% & +22.7\% & \textbf{+25.5\%} & +2.0\% & +7.4\% & \textbf{+7.2\%} & +2.1\% & -1.7\% & \textbf{+5.6\%} \\
Walker2d-v5 & SAC (5) & 3,093 & +14.9\% & +24.7\% & \textbf{+24.9\%} & +2.5\% & +16.1\% & \textbf{+9.3\%} & +3.5\% & -12.2\% & \textbf{+2.5\%} \\
Walker2d-v5 & DR-SAC (5) & 2,782 & +5.8\% & +23.0\% & \textbf{+13.9\%} & +0.2\% & +7.8\% & \textbf{-2.7\%} & +0.1\% & -11.5\% & \textbf{+2.4\%} \\
\midrule
HalfCheetah-v5 & PPO (5) & 4,797 & +22.8\% & +23.9\% & \textbf{+67.1\%} & +17.5\% & +9.9\% & \textbf{+41.3\%} & +8.8\% & -7.4\% & \textbf{+19.8\%} \\
HalfCheetah-v5 & DR-PPO (5) & 4,647 & +24.7\% & +22.1\% & \textbf{+69.9\%} & +16.0\% & +8.9\% & \textbf{+36.0\%} & +7.1\% & -14.4\% & \textbf{+19.0\%} \\
HalfCheetah-v5 & SAC (5) & 5,894 & +20.5\% & +17.3\% & \textbf{+60.5\%} & +15.4\% & +9.0\% & \textbf{+34.3\%} & +5.5\% & -8.2\% & \textbf{+16.7\%} \\
HalfCheetah-v5 & DR-SAC (5) & 5,872 & +13.4\% & +16.9\% & \textbf{+51.8\%} & +13.9\% & +7.6\% & \textbf{+33.6\%} & +3.0\% & -9.0\% & \textbf{+14.0\%} \\
\bottomrule
\end{tabular}
\end{table*}